\documentclass[10pt,twocolumn,letterpaper]{article}

\usepackage[applications]{wacv}      

\usepackage{amsmath,amssymb,amsfonts}
\usepackage{graphicx}
\graphicspath{{./}}
\usepackage{booktabs}
\usepackage{multirow}
\usepackage[table]{xcolor}
\usepackage{pifont}
\usepackage{caption}
\usepackage{enumitem}

\newcommand{\cmark}{\ding{51}}
\newcommand{\xmark}{\ding{55}}

\definecolor{lightgrayrow}{gray}{0.92}

\newcommand{\ModelName}{SHINE}

\definecolor{revblue}{RGB}{0,80,180}
\newcommand{\REMOVE}[1]{}
\newcommand{\ADD}[1]{#1}
\newcommand{\REPLACE}[2]{#2}

\definecolor{wacvblue}{rgb}{0.21,0.49,0.74}
\definecolor{lightgreenrow}{RGB}{223,240,216}
\usepackage[pagebackref,breaklinks,colorlinks,allcolors=wacvblue]{hyperref}

\usepackage{tcolorbox}
\usepackage[normalem]{ulem}
\usepackage{fontawesome5}
\usepackage{array}
\usepackage{makecell}

\def\wacvPaperID{2248}
\def\confName{WACV}
\def\confYear{2027}

\title{\ModelName: Uncertainty-Aware Specular Reflection Removal in Endoscopic Imaging with Cascaded State-Space Models}

\author{Tanishq Rachamalla$^{1}$ \quad Aryan Das$^{2}$ \quad Koushik Biswas$^{3}$\\
Moloud Abdar$^{4}$ \quad Arnab Bhattacharya$^{2}$ \quad Vinay Kumar Verma$^{2}$\\[4pt]
{\normalsize $^{1}$SAHE, Vijayawada, India \quad $^{2}$IIT Kanpur, India}\\
{\normalsize $^{3}$IIIT Delhi, India \quad $^{4}$The University of Queensland, Australia}
}

\begin{document}
\maketitle

\begin{abstract}
Specular highlights are pervasive artifacts in medical imaging modalities, in which direct illumination of moist tissue surfaces produces saturated reflections that obscure anatomical detail and degrade downstream analysis. Existing methods produce overconfident point estimate predictions without quantifying uncertainty, a critical limitation at ambiguous highlight boundaries where segmentation errors propagate into removal pipelines. We propose SHINE, a cascaded dual-pathway framework that unifies state-space models, multi-granularity spatial attention, and evidential uncertainty quantification for highlight detection and uncertainty-conditioned removal. We introduce Multi-Granularity State Space Attention (MGSSA), employing State Space Models (SSMs) at complementary channel granularities to capture long-range spatial features. Furthermore, we propose Dynamic Evidential State-Space Reasoning with Boundary-Aware Evidential Refinement (DESSR-BAER) to embed Dirichlet-based evidential reasoning within spatial state-space dynamics and boundary-guided refinement, producing \REPLACE{calibrated pixel-wise epistemic}{pixel-wise evidential} uncertainty maps. These uncertainty estimates internally gate ambiguous features and externally condition adaptive inpainting proportional to detection confidence. \REPLACE{Extensive experiments demonstrate State-of-the-Art (SoTA) performance with calibrated uncertainty, enabling high-fidelity tissue reconstruction across various settings.}{Experiments on three endoscopic benchmarks show competitive detection with the lowest HD95 on all three, consistent tissue restoration, and benchmarking of uncertainty against softmax confidence, predictive entropy, and a plain evidential baseline rather than asserting it as calibrated.
}
\end{abstract}


\section{Introduction}
\label{sec:intro}

Light renders endoscopic tissue visible, yet that same light blinds the camera observing it. Wherever illumination strikes moist tissue, as in endoscopy, laparoscopy, dermatoscopy, and surgical microscopy, specular highlights erase the anatomical detail clinicians depend upon~\cite{hfanet,endoscopy2022artefact}, corrupting lesion characterization and three-dimensional reconstruction, misleading operators, and poisoning downstream pipelines~\cite{nie2023brightness,daher2023temporal}, a cost measured in reliability, not pixels. Yet the field misreads this difficulty: \textit{a highlight is not a sharply bounded object but a graded optical event, its saturated core dissolving into a penumbra optically indistinguishable from healthy tissue.} This transition shifts with modality, tissue, fluid, and geometry, so no fixed boundary survives clinical variability~\cite{endoscopy2022artefact,daher2023temporal}; treating it as a crisp binary mask is a category error that prevailing detectors commit by design.

Current methods rely on natural image priors and dichromatic reflection models that generalize poorly to surgical tissue, where subsurface scattering and instrument-induced reflections create complex highlight patterns~\cite{funke2023partial,dhan2024}. Convolutional networks lack the global context needed to distinguish specular highlights from diffuse reflections, while \ADD{transformer alternatives scale quadratically with token count}~\cite{bansal2024mambasurvey,xing2024segmamba}. More critically, both produce overconfident predictions without modeling uncertainty, leading to unreliable decisions near ambiguous boundaries~\cite{jaeger2024qubiq,zhou2024review}. Consequently, inaccurate masks propagate errors into reflection removal, causing tissue hallucination or residual artifacts, while independent detection and restoration prevent uncertainty-guided correction~\cite{li2024endosrr,hfanet}.

\begin{tcolorbox}[
colback=blue!6, colframe=blue!55!black,
boxrule=0.8pt, arc=2mm, left=1mm,
right=1mm, top=1mm, bottom=1mm
]
\centering
\textit{\textbf{{\color{orange!85!yellow}\faLightbulb}~
Is it possible to create a model using uncertainty-guided reasoning to identify and eliminate specular reflections with more reliability?
}}
\end{tcolorbox}

We address this challenge by combining selective state space models with evidential deep learning. Selective state space models capture long-range spatial dependencies \ADD{at linear cost in sequence length}, enabling efficient modeling of both compact specular highlights and extended diffuse reflections~\cite{gu2024mamba,xing2024segmamba,yan2025scm}. Evidential deep learning represents predictions using a Dirichlet distribution, providing \ADD{evidential} pixel-wise uncertainty instead of overconfident softmax outputs~\cite{li2025uncertaintysupervised,pan2025evivlm}. \textbf{Together, these components enable context-aware spatial reasoning and reliable uncertainty estimation within a unified framework.} Consequently, confidence is learned directly from spatial evidence, allowing uncertainty to guide feature representation rather than being introduced as a post-processing step.

\textit{Despite this natural fit, the community has left the combination almost entirely unexplored in medical imaging.} State space models have advanced rapidly \ADD{in} medical segmentation, yet their potential for \ADD{uncertainty-aware highlight detection remains unexamined}~\cite{bansal2024mambasurvey,affinityumamba2025miccai}. \ADD{The nearest point of contact is AffinityUMamba~\cite{affinityumamba2025miccai}, which is likewise state-space based and uncertainty-aware; Sec.~\ref{sec:related} details how our uncertainty differs in semantics, use, and evaluation.} Evidential segmentation, conversely, has matured largely within convolutional and transformer backbones, \ADD{not embedded within SSM dynamics where evidence can be smoothed along spatial sequences}~\cite{li2025uncertaintysupervised,pan2025evivlm}. To the best of our knowledge, no prior work embeds Dirichlet-based evidential reasoning within state space dynamics to produce boundary-aware uncertainty that simultaneously gates internal features and conditions an external removal pipeline.

We identify two closely connected challenges: accurately detecting highlights of varying sizes using long-range spatial reasoning, and explicitly modeling boundary uncertainty to guide reliable restoration. \textit{Rather than treating uncertainty as a post-processing step, it should directly influence both feature learning and restoration.} To achieve this, we propose \textbf{\textit{SHINE}}, a cascaded dual-pathway framework that integrates selective state space modeling, multi-granularity spatial attention, and evidential uncertainty learning for joint highlight detection and uncertainty-guided removal. Our key contributions are as follows:

\begin{itemize}
    \item \textbf{\textit{SHINE}}: A cascaded dual-pathway framework that factorizes highlight detection into coarse localization and uncertainty-guided refinement, with confidence-gated cross-pathway connections that prevent error propagation, \ADD{evaluated against deterministic and natural image derived detectors on three endoscopic benchmarks}.

    \item \textbf{\textit{Multi-Granularity State Space Attention (MGSSA)}}: A module that employs state space models at complementary channel granularities to capture long-range spatial features, effectively representing both compact specular highlights and diffuse reflections.

    \item \textbf{\textit{\ADD{Dynamic Evidential State-Space Reasoning with Boundary-Aware Evidential Refinement (DESSR-BAER)}}}: A module that embeds Dirichlet-based evidential reasoning within \ADD{spatial state-space} dynamics \ADD{and boundary-guided refinement} to produce spatially coherent, boundary-aware detection uncertainty, used internally to gate ambiguous features and externally to condition adaptive inpainting in proportion to detection confidence.

    \item \textbf{\textit{Modality-Agnostic Multi-Pass (MAMP) Removal Pipeline}}: A pipeline that converts \ADD{evidential} detection confidence into uncertainty-guided inpainting through soft masking and confidence-weighted blending\ADD{, with one parameter setting shared across all three benchmarks}.
\end{itemize}

\section{Related Work}
\label{sec:related}
\noindent\textbf{Specular Highlight Detection and Removal}
Specular reflections degrade endoscopic image analysis by obscuring tissue structures~\cite{endoscopy2022artefact,daher2023temporal}. Early thresholding and dichromatic reflection methods~\cite{icassp} struggled under varying illumination. Recent deep models perform joint detection and restoration, including U-Net--Transformer architectures~\cite{specremoval}, EndoSRR~\cite{li2024endosrr}, capsule-specific networks~\cite{capsulehl2024,sdmffn2025}, federated learning~\cite{natarajan2024federated}, HFA-Net~\cite{hfanet}, UnReflectAnything~\cite{unreflectanything2025}, and MM-SHR~\cite{mmshr2025}. Despite improved restoration, these methods remain deterministic, assume crisp highlight boundaries, and ignore uncertainty at ambiguous regions, allowing boundary errors to propagate into inpainting and produce residual artifacts or hallucinated textures.

\noindent\textbf{Selective State Space Models.}
Representative methods include U-Mamba~\cite{ma2024umamba}, VM-UNet~\cite{ruan2024vmunet}, SegMamba~\cite{xing2024segmamba}, SCM-UNet~\cite{yan2025scm}, VM-MedSAM~\cite{mambabridge2025cvpr}, GroupMamba~\cite{groupmamba2025cvpr}, neural memory SSMs~\cite{neuralmemssm2025}, and uncertainty-aware AffinityUMamba~\cite{affinityumamba2025miccai}.  Most address organ or lesion
delineation rather than uncertainty-aware highlight removal.
\ADD{AffinityUMamba~\cite{affinityumamba2025miccai} is the closest in combining state-space modeling with explicit uncertainty estimation, but focuses on annotation uncertainty and confidence calibration rather than uncertainty-driven highlight detection and removal. SHINE instead propagates Dirichlet evidence within state-space dynamics, uses the resulting estimate to gate decoder features and condition removal, and evaluates it against softmax confidence, predictive entropy, and a plain evidential head.}

\noindent\textbf{Uncertainty Estimation.}
Uncertainty quantification is essential for reliable medical image analysis, as emphasized by QUBIQ~\cite{jaeger2024qubiq} and recent surveys~\cite{mehrtens2024unified,zhou2024review}. Evidential Deep Learning (EDL)~\cite{yoon2024density} models predictions with Dirichlet distributions, while SURE~\cite{li2025uncertaintysupervised}, EviVLM~\cite{pan2025evivlm}, uncertainty-aware vision-language segmentation~\cite{das2026uncertainty}, DyCON~\cite{dycon2025cvpr}, MAUP~\cite{maup2025miccai}, aleatoric flow matching~\cite{huynh2025aleatoric}, and flexible evidential learning~\cite{fedl2025} improve uncertainty modeling despite calibration concerns~\cite{yoon2024mirage}. Diffusion models provide strong generative priors that can be conditioned, adapted and finetuned efficiently~\cite{das2026unityattentionflownetworks,das2026efficienttextguidedconvolutionaladapter,das2026crosstokenlinearadaptermodules,das2026saldselfreferencedadvantagelearning,das2026learningrelativedifficultyreducing} and also support detection and classification~\cite{das2025generative}, but their iterative sampling is costly for frame-rate endoscopy. Existing inpainting methods, including MaskMedPaint~\cite{maskmedpaint2024} and LaMa~\cite{suvorov2022lama}, \ADD{rely} on fixed masks and \ADD{do not incorporate} segmentation uncertainty, \ADD{whereas SHINE couples} evidential uncertainty \ADD{with} selective state-space dynamics for boundary-aware \ADD{removal}.

\section{Methodology}

In this section, we present the proposed architecture. We first give an \textit{Overview} (\S\ref{sec:overview}) of the cascaded dual-pathway design, then describe its \textit{Feature Extraction Modules} (\S\ref{sec:modules}), including the novel \textit{Multi-Granularity State-Space Attention}. We next introduce \textit{DESSR-BAER} (\S\ref{sec:dessr}), the evidential reasoning module at the core of the refinement pathway, followed by the joint \textit{Training Objective} (\S\ref{sec:loss}). Finally, we describe \textit{MAMP} (\S\ref{sec:mamp}), the uncertainty-conditioned removal pipeline.

\begin{figure*}[t]
    \vspace{-3mm}
    \centering
    \includegraphics[width=0.9\linewidth]{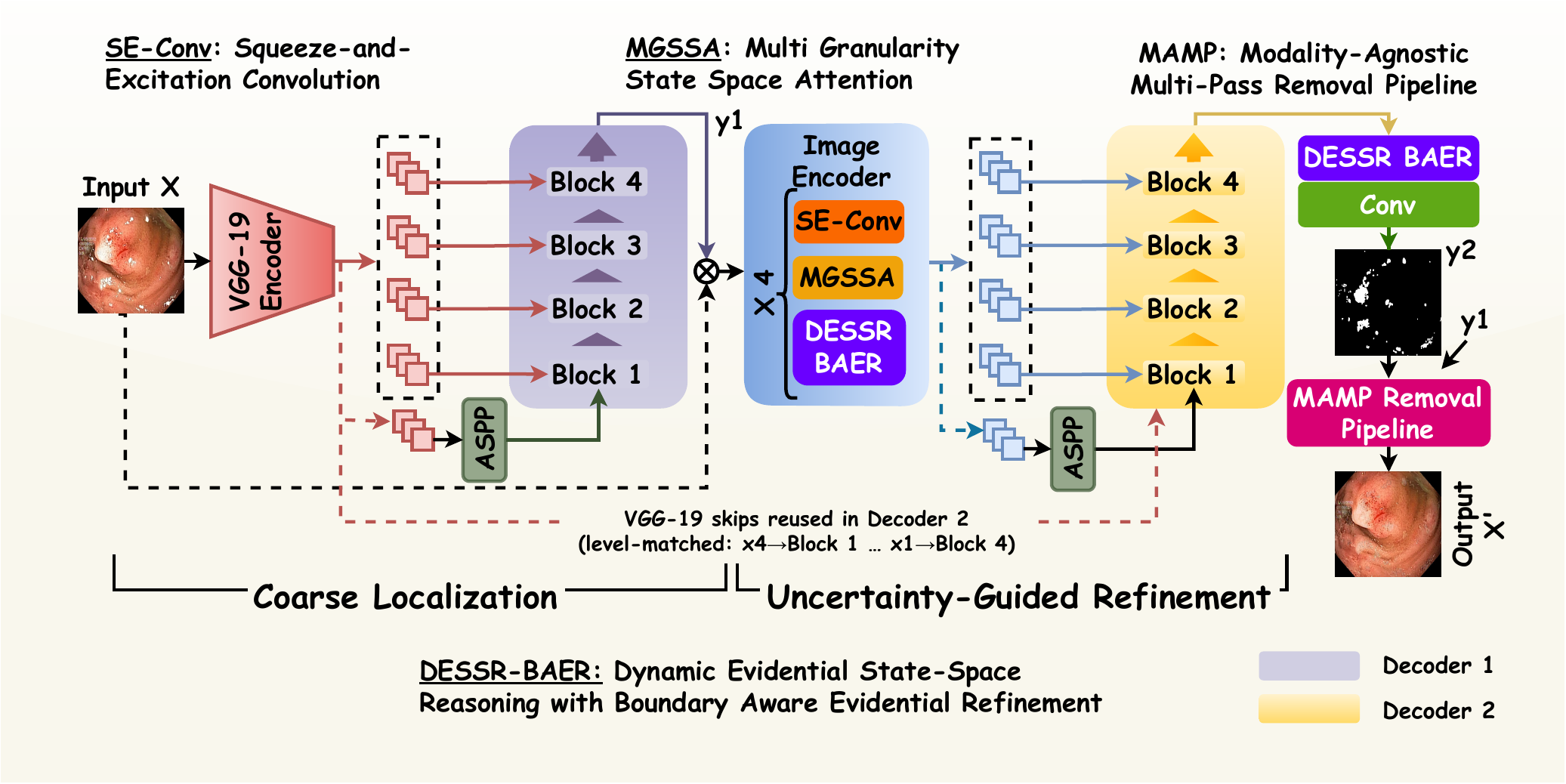}

    \vspace{-2mm}

    \caption{\textbf{Architecture.} Pathway~1 (coarse localization):
      VGG-19 + ASPP + SE-augmented skips produce $\hat{M}_1$. Pathway~2
      (uncertainty-guided refinement): a hybrid encoder-decoder with
      MGSSA and DESSR-BAER refines $I'=I\odot\hat{M}_1$, producing the
      confidence-gated mask $\hat{M}_{\mathrm{conf}}$ and uncertainty
      map~$\mathcal{U}$. MAMP then conditions LaMa inpainting on
      $\hat{M}_{\mathrm{conf}}$ to yield the restored image $X'$.}
    \label{fig:model}
    \vspace{-3mm}
\end{figure*}

\begin{figure}[t]
    \centering
    \includegraphics[width=0.8\linewidth]{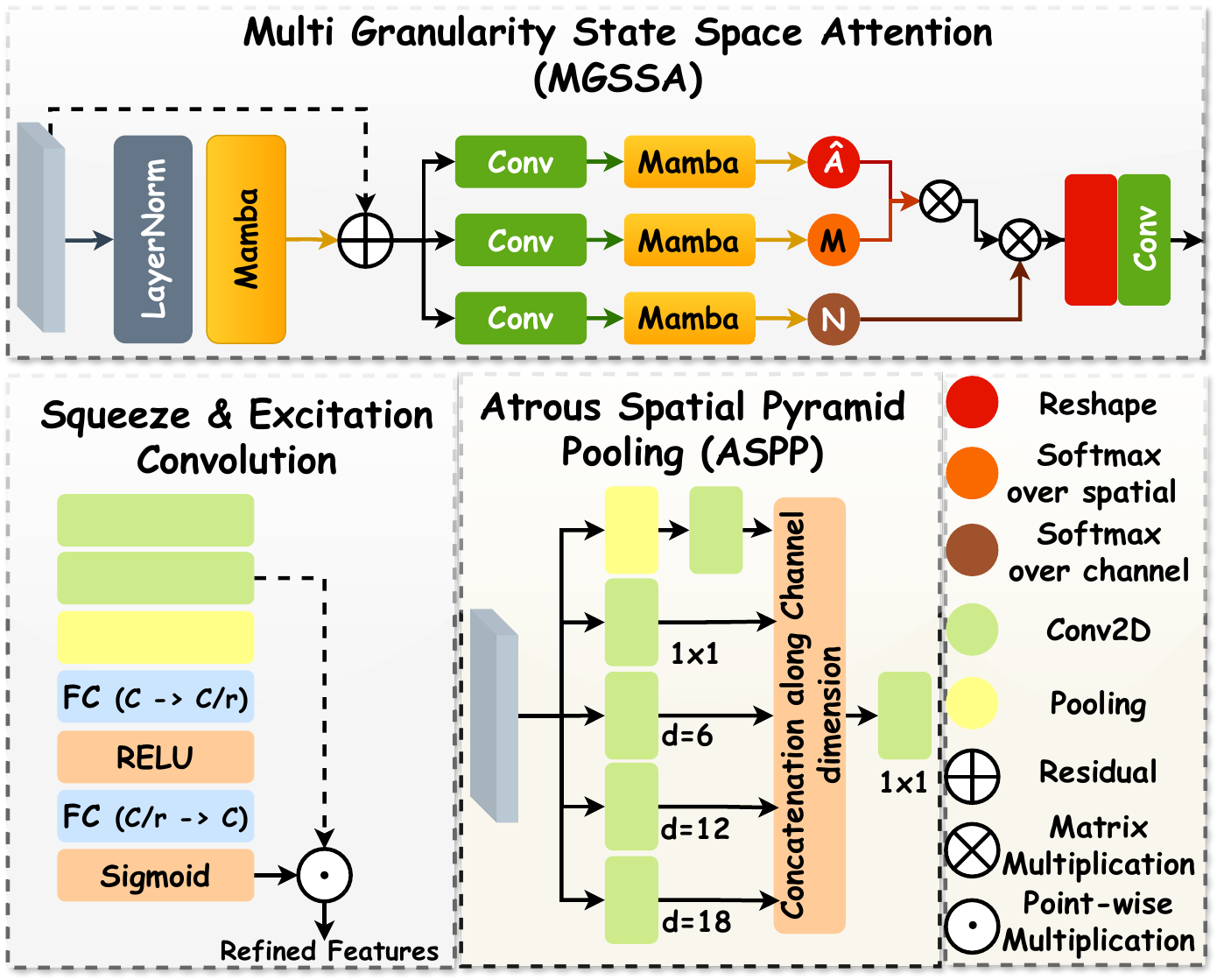}
    \vspace{-2mm}
    \caption{\textbf{Feature modules.} (Top)~MGSSA's dual-granularity
      SSM query/key/value branches. (Bottom-left)~SE-Conv channel
      recalibration. (Bottom-middle)~ASPP multi-scale dilated context.}
    \label{fig:modules}
    \vspace{-4mm}
\end{figure}

\begin{figure*}[t]
    \vspace{-3mm}
    \centering
    \includegraphics[width=0.8\linewidth, height=5.8cm]{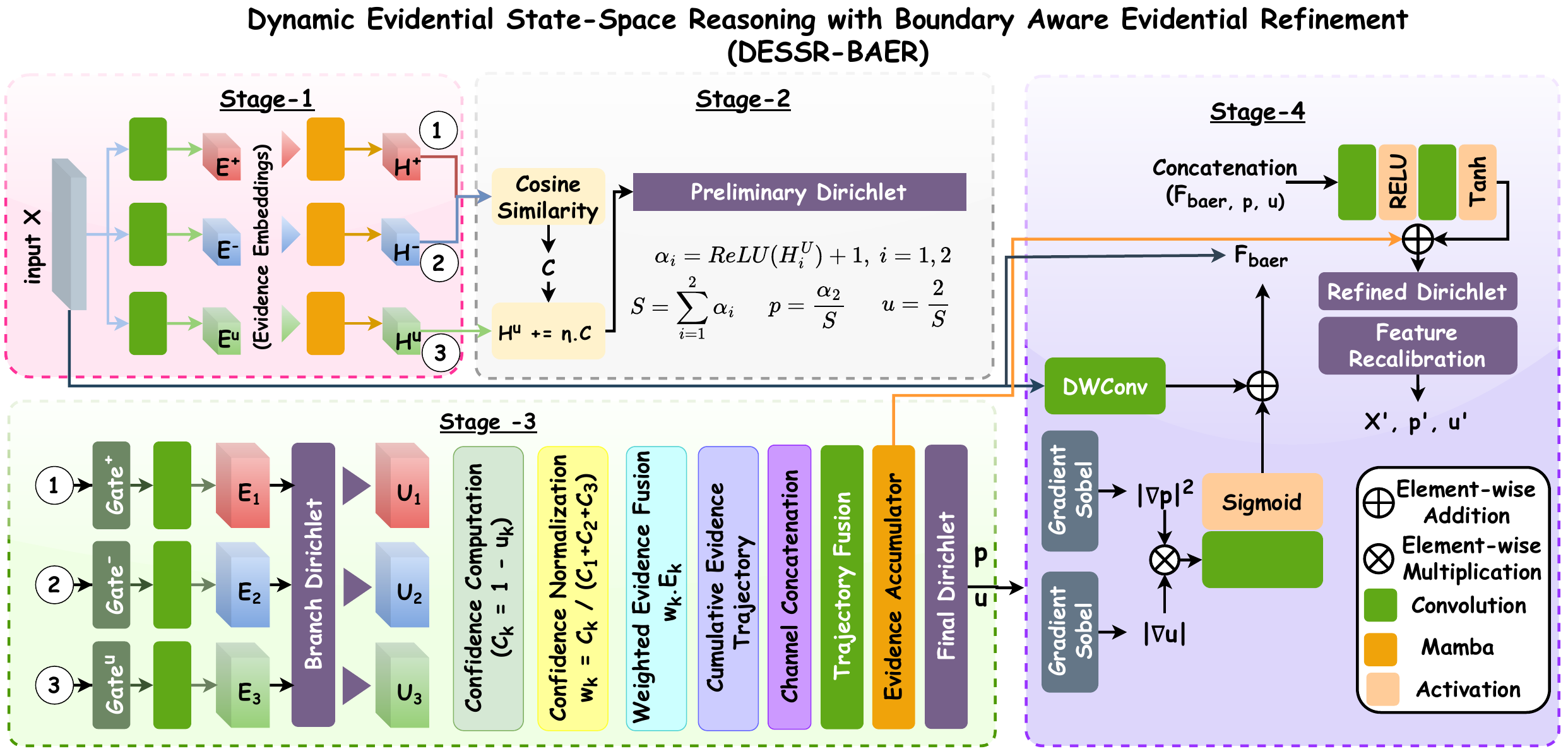}

    \vspace{-2mm}

    \caption{\textbf{DESSR-BAER architecture.} Stage~1 propagates three evidence streams ($E^+,E^-,E^u$) through dedicated Mamba layers. Stage~2 uses a contradiction map $\mathcal{C}$ between $H^+,H^-$ to gate uncertainty-aware state transitions. Stage~3 fuses a confidence-weighted evidence trajectory into $E_{\mathrm{init}}$. BAER uses Sobel boundary saliency $B$ to gate residual evidential correction $\Delta E$, yielding $(p,\mathcal{U})$.}
    \label{fig:dessr_baer}
    \vspace{-3mm}
\end{figure*}

\subsection{Overview}
\label{sec:overview}

Specular highlights and saturated reflections common in endoscopy, laparoscopy, dermatoscopy, and ophthalmoscopy degrade both clinical interpretation and downstream vision tasks. Their boundaries are inherently ambiguous because saturated cores transition gradually into diffuse reflections, making hard binary predictions overconfident. \REPLACE{Unlike prior methods that apply post hoc uncertainty calibration, SHINE estimates uncertainty}{Unlike prior methods that estimate uncertainty post hoc, SHINE estimates it} through the proposed DESSR-BAER module (Sec.~\ref{sec:dessr}) and uses it to guide both feature propagation and highlight removal.

Given $I \in \mathbb{R}^{3 \times H \times W}$ (Fig.~\ref{fig:model}), SHINE is a cascaded dual-pathway network: a coarse pathway localizes highlights, while a refinement pathway combines hybrid state-space modeling and evidential learning to refine boundaries, producing Dirichlet parameters $(\alpha_0,\alpha_1)$ that yield probability and uncertainty for confidence-gated mask generation:
\begin{equation}
    \hat{M}_{\mathrm{conf}} = \sigma(y_2)\odot(1-\mathcal{U}),
    \label{eq:conf_mask}
\end{equation}
where $y_2\!\in\!\mathbb{R}^{1\times H\times W}$ are refinement logits and $\mathcal{U}\!\in\![0,1]^{H\times W}$ is the \REPLACE{epistemic}{evidential} uncertainty map, obtained by collecting the per-pixel uncertainty $u$ of Eq.~\eqref{eq:dirichlet} over all spatial positions. A pixel confidently flagged as highlight but also flagged as \emph{uncertain} is suppressed, since a high $\sigma(y_2)$ is multiplied by a low $(1{-}\mathcal{U})$. $\hat{M}_{\mathrm{conf}}$ conditions MAMP removal (Sec.~\ref{sec:mamp}), yielding the restored image $X'$. \ADD{Detection metrics are reported on $\hat{M}_{\mathrm{conf}}$, not the ungated $\hat{M}_2=\sigma(y_2)$; MAMP is downstream and does not affect them.}

\subsection{Cascaded Dual-Pathway Architecture}

Highlights are trivial to \emph{find} coarsely (they are the brightest pixels) but hard to \emph{delineate} precisely; we therefore spend a cheap convolutional pass on localization and reserve the network's capacity for refining only the flagged regions.

\noindent\textbf{Pathway 1 (Coarse Localization).} A pre-trained VGG-19 encoder $\mathcal{E}_1$ extracts features $\{e_1^l\}_{l=1}^{5}$ across five scales; the deepest map $e_1^5\!\in\!\mathbb{R}^{512\times\frac{H}{16}\times\frac{W}{16}}$ is passed through Atrous Spatial Pyramid Pooling (ASPP, Sec.~\ref{sec:modules}) before decoder $\mathcal{D}_1$ upsamples and merges skips $\{e_1^l\}_{l=1}^{4}$ via SE-augmented blocks:
\begin{equation}
    d_1^l = \operatorname{SE\text{-}Conv}\!\bigl(
        [\operatorname{Up}(d_1^{l+1})\;\|\; e_1^l]\bigr), \hspace{1mm}
    d_1^5 = \operatorname{ASPP}(e_1^5),
    \label{eq:dec1}
\end{equation}
with $\|$ channel concatenation and $\operatorname{Up}$ bilinear upsampling. $d_1^1$ is projected to logits $y_1$, giving the deliberately loose coarse mask $\hat{M}_1=\sigma(y_1)$.

\noindent\textbf{Pathway 2 (Uncertainty-Guided Refinement).} $I'=I\odot\hat{M}_1$ suppresses non-highlight background so $\mathcal{E}_2$ spends its capacity on detected regions and their boundaries. Each of its four stages applies, in sequence, SE-Conv, MGSSA (Sec.~\ref{sec:modules}), a global Mamba layer, and a DESSR-BAER module (Sec.~\ref{sec:dessr}) that produces a per-stage uncertainty estimate. The bottleneck $e_2^4$ passes through a second ASPP, and decoder $\mathcal{D}_2$ fuses skips from \emph{both} encoders, gated at every level $l$ by the local DESSR-BAER uncertainty $u_{\mathrm{dec}}^l$:
\begin{equation}
    d_2^l = \operatorname{SE\text{-}Conv}\!\bigl(
        [\operatorname{Up}(d_2^{l+1})\,\|\, e_1^l\,\|\, e_2^l]\bigr)
        \odot(1-u_{\mathrm{dec}}^{l}).
    \label{eq:dec2}
\end{equation}
This gating is what prevents error accumulation across decoder levels: ambiguous activations are damped before they propagate. A terminal DESSR-BAER on $d_2^1$ yields $F_{\mathrm{refined}},p,\mathcal{U}$; a $1{\times}1$ conv maps $F_{\mathrm{refined}}\!\to\!y_2$, giving $\hat{M}_{\mathrm{conf}}$ (Eq.~\eqref{eq:conf_mask}). The terminal module thus exposes two probability readouts of the same features: the Dirichlet mean $p$ (used for uncertainty and the MSE term) and the logit mask $\hat{M}_2=\sigma(y_2)$ (used for BCE/Dice).

\subsection{Feature Extraction Modules}
\label{sec:modules}

\noindent\textbf{Squeeze-and-Excitation Convolution (SE-Conv).} SE-Conv is a channel recalibration block: it lets every convolutional stage in the network re-weight its own output channels, amplifying those that are informative for the current input and suppressing those that are not, rather than treating all channels as equally relevant. It wraps a ConvBlock (two $3{\times}3$ BatchNorm+ReLU convolutions) with a squeeze-and-excitation gate. Given $X\!\in\!\mathbb{R}^{C\times H'\times W'}$,
\begin{equation}
    \operatorname{SE\text{-}Conv}(X)=X\odot\sigma\!\bigl(W_2\cdot
        \operatorname{ReLU}(W_1\cdot\operatorname{AvgPool}(X))\bigr),
    \label{eq:se}
\end{equation}
where $W_1\!\in\!\mathbb{R}^{C/\rho\times C}$ and $W_2\!\in\!\mathbb{R}^{C\times C/\rho}$ bottleneck the pooled descriptor through a reduction ratio $\rho$ (chosen empirically) before expanding it back to a per-channel gate. This is the workhorse block used throughout both encoders and decoders.

\noindent\textbf{Atrous Spatial Pyramid Pooling (ASPP).} A single bottleneck feature map must serve both compact, point-like highlights and broad, diffuse ones, regions whose effective scale differs by an order of magnitude. ASPP addresses this by aggregating context at several receptive-field sizes in parallel, rather than committing the bottleneck to a single fixed scale: a global-pooling branch, a $1{\times}1$ branch, and a set of dilated $3{\times}3$ branches are computed side by side and fused. Given $X\!\in\!\mathbb{R}^{C\times H'\times W'}$,
\begin{equation}
\begin{aligned}
    \operatorname{ASPP}(X) &= W_p\bigl[
    \operatorname{Up}(\operatorname{Conv}_{1\times1}(\operatorname{AvgPool}(X)))\,\|\\
    &\operatorname{Conv}_{1\times1}(X)\,\|\,
     \bigl\{\operatorname{Conv}^{r}_{3\times3}(X)\bigr\}_{r\in\mathcal{R}}\bigr],
\end{aligned}
\label{eq:aspp}
\end{equation}
with dilation rates $r\in\mathcal{R}=\{6,12,18\}$ spanning the highlight-size distribution, and $W_p$ the terminal $1{\times}1$ projection that fuses the concatenated branches back to $C$ channels. ASPP is applied identically at both bottlenecks (Eqs.~\eqref{eq:dec1}, \eqref{eq:dec2}).

\subsubsection{Multi-Granularity State-Space Attention (MGSSA)}
\label{sec:mgssa}

Highlights span pinpoint specular dots to broad diffuse glare, a scale range that costs deep stacks to capture with convolutions, or grows quadratically with self-attention. MGSSA addresses this by replacing double attention's convolutional query/key/value projections with dedicated Mamba SSMs at two channel granularities\REMOVE{, retaining a global receptive field at linear cost}\ADD{, an engineering choice whose cost we measure rather than assert}.

\noindent\textbf{Dual-Granularity SSM Projections.} Given $F\!\in\!\mathbb{R}^{C\times H'\times W'}$, a residual branch first gives $F_{\mathrm{SSM}}=\operatorname{Mamba}(\operatorname{LN}(F))+F$, from which three $1{\times}1$ projections feed dedicated SSMs for query/key/value:
\begin{equation}
\begin{aligned}
    Q   &= \operatorname{SSM}_f(W_Q F_{\mathrm{SSM}}),\;
           W_Q\!\in\!\mathbb{R}^{d_a\times C},\\[2pt]
    K,V &= \operatorname{SSM}_s(W_{\{K,V\}}F_{\mathrm{SSM}}),\;
           W_{\{K,V\}}\!\in\!\mathbb{R}^{\frac{d_a}{2}\times C}.
\end{aligned}
\label{eq:mgssa_qkv}
\end{equation}
$\operatorname{SSM}_f$ runs at full dimension $d_a$ for coarse global structure; $\operatorname{SSM}_s$, at half that dimension, has weights \emph{shared} across the $K$ and $V$ projections as an implicit regularizer, tying their representations together.

\noindent\textbf{Bilinear Pooling Aggregation.} With $N{=}H'W'$ spatial tokens \ADD{flattened in row-major order}, so that $Q\!\in\!\mathbb{R}^{d_a\times N}$ and $K,V\!\in\!\mathbb{R}^{\frac{d_a}{2}\times N}$, the query/key/value maps are aggregated via bilinear pooling rather than quadratic dot-product attention. Bilinear pooling captures second-order channel--spatial co-occurrence in a single $d_a\times\frac{d_a}{2}$ descriptor at linear cost in $N$:
\begin{equation}
    \operatorname{MGSSA}(F)
    = W_{\mathrm{rec}}\bigl(Q\cdot\bar{K}^{\!\top}\!\cdot\hat{V}\bigr)
      +F,
    \label{eq:mgssa_out}
\end{equation}
where $\bar{K}=\operatorname{softmax}_{\mathrm{spatial}}(K)$, $\hat{V}=\operatorname{softmax}_{\mathrm{channel}}(V)$, and $W_{\mathrm{rec}}\!\in\!\mathbb{R}^{C\times d_a}$ projects back to $C$ channels for the residual sum.

\subsection{DESSR-BAER Module}
\label{sec:dessr}

A point-estimate segmentation head carries no notion of how much evidence backs it, a poor fit for highlight boundaries, where an overconfident hard mask gets inpainted aggressively, mistakes included. \textbf{DESSR-BAER} instead places a Dirichlet $\operatorname{Dir}(\alpha_0,\alpha_1)$ over $K{=}2$ class probabilities (the binary highlight/background partition) and uses its \REPLACE{epistemic}{evidential} uncertainty to gate feature propagation directly. Unlike standard evidential deep learning, which regresses evidence independently per pixel, DESSR-BAER propagates evidence through state-space dynamics for spatial coherence, models contradiction between positive and negative evidence as an explicit gating signal, and refines the resulting uncertainty at object boundaries through a dedicated correction stage (BAER). Throughout, raw $K$-channel evidence $e\!\in\!\mathbb{R}^{K}$ is mapped to probability/uncertainty by a single reused operator $\Psi(e)\mapsto(p,u)$:
\begin{equation}
    \small
    \alpha_c = \operatorname{ReLU}(e_c)+1,\;\;
    S = \sum_{c=0}^{K-1}\alpha_c,\;\;
    p = \tfrac{\alpha_1}{S},\;\;
    u = \tfrac{K}{S}.
    \label{eq:dirichlet}
\end{equation}
Strong evidence grows $S$ and drives $u\to0$; ambiguous regions stay at $S\!\approx\!K$, $u\to1$.

\noindent\textbf{Stage 1: Evidence State-Space Dynamics.} Estimating evidence per pixel independently yields noisy, spatially incoherent uncertainty, so $F$ is first projected by $W_k\!\in\!\mathbb{R}^{K\times C}$ into positive/negative/uncertainty evidence streams $E^k=W_k F$ ($k\in\{+,-,u\}$), each propagated through its own dedicated Mamba layer for spatial coherence:
\begin{equation}
    H^k = \operatorname{Mamba}_k(E^k), \qquad k\in\{+,-,u\}.
    \label{eq:stage1}
\end{equation}

\noindent\textbf{Stage 2: Contradiction-Aware Gated Transitions.} Simultaneous activation in both the positive and negative streams signals genuine conflict, not mere absence of evidence. We quantify this with a contradiction map $\mathcal{C}$, the clamped cosine similarity between the two streams:
\begin{equation}
    \mathcal{C}(i,j) =\left(
        \frac{H^+(i,j)\cdot H^-(i,j)}
             {\|H^+(i,j)\|_2\|H^-(i,j)\|_2+\epsilon}
    \right)_{\!+}.
    \label{eq:contra}
\end{equation}
This is injected into the uncertainty stream, $H^u\leftarrow H^u+\eta\,\mathcal{C}$ ($\eta$ a learnable scalar, initialized to a small empirically chosen value), and the resulting uncertainty $u$, the uncertainty channel of $\Psi(H^u)$, gates adaptive updates of all three streams,
\begin{equation}
\begin{aligned}
    \gamma^k &= \sigma(W_{\gamma}^k u + b_{\gamma}^k), \quad
    \lambda^k = \sigma(W_{\lambda}^k(1-u)+b_{\lambda}^k),\\
    H^k &\leftarrow \gamma^k\odot H^k + \lambda^k\odot E^k,
\end{aligned}
\label{eq:gating}
\end{equation}
\REPLACE{so that settled states ($u\to1$) are preserved by $\gamma^k\to1$ while fresh evidence is injected by $\lambda^k\to1$ when $u\to0$.}{Both gates are learned, not prescribed: the weights are unconstrained, so these limits are not enforced by construction.} The gated states are read out into ordered branch evidences $E_1{=}W_{\mathrm{head}}^+H^+$, $E_2{=}W_{\mathrm{head}}^-H^-$, $E_3{=}W_{\mathrm{head}}^uH^u$, each in $\mathbb{R}^{K}$.

\noindent\textbf{Stage 3: Dynamic Evidence Accumulation.} The three branches should not be averaged blindly: indexing them by $m\in\{1,2,3\}$, each gets a confidence weight $w_m=(1-u_m)/\sum_{n}(1-u_n+\epsilon)$ from its own uncertainty $u_m$ (the uncertainty channel of $\Psi(E_m)$), and a cumulative trajectory $T_m=\sum_{n\le m}w_nE_n$ is stacked and fused by a final Mamba layer,
\begin{equation}
    E_{\mathrm{init}} = \operatorname{ReLU}\!\bigl(
        \operatorname{Mamba}_{\mathrm{acc}}(W_T[T_1\|T_2\|T_3])\bigr),
    \label{eq:einit}
\end{equation}
giving $(p_{\mathrm{init}},\mathcal{U}_{\mathrm{init}})=\Psi(E_{\mathrm{init}})$.

\noindent\textbf{Boundary-Aware Evidential Refinement (BAER).} The largest remaining error sits at the boundary, where $\mathcal{U}_{\mathrm{init}}$ and $p_{\mathrm{init}}$ change fastest; BAER locates it via Sobel \emph{gradients} (detached, no backprop through the fixed kernels) rather than absolute values, fuses them into a saliency map $B$, and uses it to gate a depthwise boundary refinement:
\begin{equation}
\begin{aligned}
    B &= \sigma\!\bigl(W_B[\,|\nabla\mathcal{U}_{\mathrm{init}}|
        \;\|\;|\nabla p_{\mathrm{init}}|\,]+b_B\bigr),\\
    &F_{\mathrm{baer}} = F + B\odot\operatorname{DWConv}_{3\times3}(F).
\end{aligned}
\label{eq:boundary_fbaer}
\end{equation}
A two-layer conv head
reads $R=[F_{\mathrm{baer}}\|\mathcal{U}_{\mathrm{init}} \|p_{\mathrm{init}}]$ and proposes a residual correction $\Delta E=\tanh(\operatorname{Conv}(\operatorname{ReLU}( \operatorname{Conv}(R))))$, applied with a learnable step size $\lambda_b$, initialized small so the correction nudges rather than overrides the Stage~3 estimate:
\begin{equation}
    E' = E_{\mathrm{init}} + |\lambda_b|(B\odot\Delta E),
    \qquad (p,\mathcal{U}) = \Psi(E').
    \label{eq:corrected_e}
\end{equation}
Output features are finally recalibrated with this refined uncertainty and the Stage~2 contradiction map,
\begin{equation}
    F_{\mathrm{refined}} = F_{\mathrm{baer}}\odot(1-\mathcal{U})
      + W_{\mathrm{recal}}([F_{\mathrm{baer}}\|\mathcal{U}\|\mathcal{C}]),
    \label{eq:frecal}
\end{equation}
with $W_{\mathrm{recal}}$ a $1{\times}1$ conv on the $(C{+}2)$-channel input.

\subsection{Training Objective}
\label{sec:loss}

Both pathways are trained jointly, so coarse-mask errors are corrected through gradients from the refinement pathway rather than separate training:
\begin{equation}
\begin{aligned}
    \mathcal{L}_{\mathrm{total}}
    = \;&\sum_{t=1}^{2}\!\bigl[
        \mathcal{L}_{\mathrm{BCE}}(\hat{M}_t,M_{\mathrm{gt}})
       +\mathcal{L}_{\mathrm{Dice}}(\hat{M}_t,M_{\mathrm{gt}})\bigr]
      +\mathcal{L}_{\mathrm{MSE}}\\
      +\;&\lambda_{\mathrm{kl}}\mathcal{L}_{\mathrm{kl}}
       +\lambda_{\mathrm{contra}}\mathcal{L}_{\mathrm{contra}}
       +\lambda_{\mathrm{boundary}}\mathcal{L}_{\mathrm{boundary}},
\end{aligned}
\label{eq:total_loss}
\end{equation}
with $\hat{M}_2=\sigma(y_2)$, binary cross-entropy (BCE) and Dice applied to \emph{both} $\hat{M}_1,\hat{M}_2$ so the coarse pathway is directly supervised. The four auxiliary terms align $p$ with the ground truth, penalize hallucinated evidence via the digamma function $\psi(\cdot)$, minimize the contradiction map of Eq.~\eqref{eq:contra}, and \REPLACE{sharpen $\hat{M}_2$'s boundaries}{penalize total variation in $\hat{M}_2$}, respectively:
\begin{equation}
\footnotesize
\begin{aligned}
    &\mathcal{L}_{\mathrm{MSE}} = \|p-M_{\mathrm{gt}}\|_2^2, \hspace{1mm}
    \mathcal{L}_{\mathrm{kl}} = \!\sum_{c=0}^{K-1}(\alpha_c{-}1)[\psi(\alpha_c){-}\psi(S)],\\
    &\mathcal{L}_{\mathrm{contra}} = \tfrac{1}{H'W'}\!\sum_{i,j}\mathcal{C}(i,j), \\
    &\mathcal{L}_{\mathrm{boundary}} = \tfrac{1}{HW}\!\sum_{i,j}
    \bigl(|\nabla_x\hat{M}_2|{+}|\nabla_y\hat{M}_2|\bigr).
\end{aligned}
\label{eq:aux_losses}
\end{equation}
\ADD{$\mathcal{L}_{\mathrm{kl}}$ omits the log-Gamma normalizer and is an evidence regularizer, not a full KL; $\mathcal{L}_{\mathrm{boundary}}$ is total variation on $\hat{M}_2$, suppressing speckle rather than sharpening.} The weights $\lambda_{\mathrm{kl}},\lambda_{\mathrm{contra}}, \lambda_{\mathrm{boundary}}$ are each chosen empirically to stay small relative to BCE/Dice/MSE, since these three terms regularize rather than drive training.

\subsection{Uncertainty-Conditioned Highlight Removal}
\label{sec:mamp}

A mask alone does not remove a highlight cleanly: inpainting saturated pixels directly blurs texture, since the inpainter has no color context once the original pixels are gone. The \textbf{Modality-Agnostic Multi-Pass (MAMP)} pipeline turns $\mathcal{U}$ and $y_2$ into soft-gated restoration, run for a small number of passes (chosen empirically) with progressively relaxed detection thresholds, so an initial pass removes prominent highlights and a subsequent pass catches residuals; operating on HSV specularity and predicted uncertainty alone, \REPLACE{it needs no modality-specific tuning}{its parameters are fixed across all three benchmarks}.

Each pass: (1)~$\hat{M}_{\mathrm{conf}}$ is binarized, dilated with an elliptical kernel sized to cover highlight fringes, then Gaussian-blurred for a soft edge, and modulated by per-pixel HSV specularity, giving the soft mask $M_{\mathrm{soft}}$; (2)~highlights are pre-darkened toward the local non-highlight mean $I_{\mathrm{local}}$ (masked Gaussian filtering), closing the color gap the inpainter would otherwise bridge blindly; (3)~the pre-attenuated image and the binarized hard mask are inpainted by pre-trained LaMa~\cite{suvorov2022lama} into $I_{\mathrm{inp}}$; (4)~a border ring around the highlight region, sized empirically, supplies per-channel statistics that correct residual color drift; (5)~the result is alpha-composited back with the soft mask:
\begin{equation}
\footnotesize
\begin{aligned}
    I_{\mathrm{local}} &= \frac{G_\sigma(I\odot(1{-}M_{\mathrm{soft}}))}
           {G_\sigma(1{-}M_{\mathrm{soft}})+\epsilon},\\
    I_{\mathrm{att}} &= I\odot(1{-}\gamma_a M_{\mathrm{soft}})
     +I_{\mathrm{local}}\gamma_a M_{\mathrm{soft}},\\
    I_{\mathrm{cor}}^c &= (I_{\mathrm{inp}}^c{-}\mu_{\mathrm{inp}}^c)
      \tfrac{s_{\mathrm{orig}}^c}{s_{\mathrm{inp}}^c}
      +\mu_{\mathrm{orig}}^c,\\
    I_{\mathrm{out}} &= I_{\mathrm{cor}}\odot M_{\mathrm{soft}}
     +I\odot(1{-}M_{\mathrm{soft}}),
\end{aligned}
\label{eq:mamp}
\end{equation}
where $\gamma_a\in(0,1)$ is an empirically chosen blend strength, $G_\sigma$ a Gaussian filter, and $(\mu^c,s^c)$ are the per-channel mean and standard deviation computed over the border ring on both images wherever $M_{\mathrm{soft}}$ exceeds a small empirically chosen threshold. On the subsequent pass, $I_{\mathrm{out}}$ feeds back in as $I$ with the brightness and saturation detection thresholds relaxed, targeting faint highlights missed previously; the $I_{\mathrm{out}}$ of the final pass is the restored image $X'$ of Fig.~\ref{fig:model}.

\section{Experiments}

\begin{table*}
\vspace{-3mm}
\tiny
\centering
\caption{Comparison with state-of-the-art methods for specular highlight detection and removal on CVC-ClinicDB, Kvasir-SEG, and ENDORR. Detection metrics: IoU, Dice, Precision, Recall, Accuracy, and Matthews correlation coefficient (MCC) (all in \%, $\uparrow$), and 95th-percentile Hausdorff distance (HD95, pixels, $\downarrow$). Removal quality: PSNR (dB, $\uparrow$) and SSIM (\%, $\uparrow$). Complexity is reported in GFLOPs ($256\times256$ input) and parameters (M). \REPLACE{\textbf{Bold} indicates the best result; \ModelName{} (Ours) is highlighted in gray.}{\textbf{Bold} indicates the best result and \underline{underline} the second best; \ModelName{} (Ours) is shaded.} All baselines are retrained on identical splits.}
\label{tab:quanti}
\vspace{-2mm}
\resizebox{\textwidth}{!}{
\begin{tabular}{
>{\centering\arraybackslash}c 
>{\centering\arraybackslash}c
*{2}{>{\centering\arraybackslash}c}
*{7}{>{\centering\arraybackslash}c} 
*{2}{>{\centering\arraybackslash}c}
}
\toprule

\multirow{2}{*}{\textbf{Dataset}} & 
\multirow{2}{*}{\textbf{Model}} &
\multirow{2}{*}{\textbf{GFLOPs}} &
\multirow{2}{*}{\textbf{Params}}
& \multicolumn{7}{c}{\textbf{Detection}}
& \multicolumn{2}{c}{\textbf{Removal}} \\

\cmidrule(lr){5-11} \cmidrule(lr){12-13}

& & & 
& \textbf{IoU (\%) $\uparrow$} 
& \textbf{Dice (\%) $\uparrow$} 
& \textbf{Prec. (\%) $\uparrow$} 
& \textbf{Rec. (\%) $\uparrow$} 
& \textbf{Acc. (\%) $\uparrow$} 
& \textbf{MCC (\%) $\uparrow$} 
& \textbf{HD95 $\downarrow$}
& \textbf{PSNR (dB) $\uparrow$} 
& \textbf{SSIM (\%) $\uparrow$} \\

\midrule

\multirow{7}{*}{\rotatebox{90}{\textbf{CVC}}}
& M2-Net~\cite{specularremoval} & 185.4 & 15.2M & 11.11 & 17.73 & 11.79 & 68.59 & 88.76 & 23.01 & 135.06 & 20.04 & 88.52 \\
& TSHRNet~\cite{tshrnet} & 74.5 & 118.8M & 24.22 & 33.97 & 32.53 & 62.19 & 94.45 & 37.45 & 75.58 & \REPLACE{27.75}{\underline{27.75}} & \REPLACE{96.74}{\underline{96.74}} \\
& SpecRemoval~\cite{specremoval} & 203.3 & 53.4M & \REPLACE{62.29}{\underline{62.29}} & \REPLACE{71.11}{\underline{71.11}} & 77.71 & 70.24 & \REPLACE{99.74}{\underline{99.74}} & \REPLACE{72.32}{\underline{72.32}} & \REPLACE{24.29}{\underline{24.29}} & 19.11 & 84.66 \\
& ICASP~\cite{icassp} & 12.8 & 4.2M & 9.58 & 15.61 & 10.24 & 63.49 & 88.91 & 20.37 & 139.41 & 19.17 & 86.64 \\
& EndoSRR~\cite{li2024endosrr} & 22.6 & 92.5M & 55.75 & 65.54 & \REPLACE{78.25}{\underline{78.25}} & 61.28 & 99.65 & 67.26 & 31.14 & 16.66 & 73.36 \\
& HFANet~\cite{hfanet} & 15.0 & 0.206M & 42.61 & 54.18 & 43.39 & \REPLACE{83.23}{\underline{83.23}} & 99.06 & 57.77 & 92.29 & 17.31 & 80.43 \\
& \cellcolor{lightgreenrow}\textbf{\ModelName{} (Ours)}
& \cellcolor{lightgreenrow}58.43
& \cellcolor{lightgreenrow}30.34M
& \cellcolor{lightgreenrow}\textbf{76.65}
& \cellcolor{lightgreenrow}\textbf{85.30}
& \cellcolor{lightgreenrow}\textbf{87.11}
& \cellcolor{lightgreenrow}\textbf{85.06}
& \cellcolor{lightgreenrow}\textbf{99.80}
& \cellcolor{lightgreenrow}\textbf{85.58}
& \cellcolor{lightgreenrow}\textbf{14.74}
& \cellcolor{lightgreenrow}\textbf{40.17}
& \cellcolor{lightgreenrow}\textbf{99.31} \\

\midrule
\multirow{7}{*}{\rotatebox{90}{\textbf{KVASIR}}}
& M2-Net~\cite{specularremoval} & 185.4 & 15.2M & 26.78 & 39.91 & 40.68 & 49.55 & 96.17 & 40.52 & 65.97 & 23.50 & 96.44 \\
& TSHRNet~\cite{tshrnet} & 74.5 & 118.8M & 25.33 & 37.11 & 32.63 & 69.33 & 91.73 & 40.06 & 60.03 & 21.77 & 93.61 \\
& SpecRemoval~\cite{specremoval} & 203.3 & 53.4M & \textbf{74.40} & \textbf{84.89} & \underline{84.46} & \underline{85.49} & \textbf{99.36} & \textbf{84.60} & \underline{4.02} & 16.55 & 82.19 \\
& ICASP~\cite{icassp} & 12.8 & 4.2M & 32.42 & 46.59 & 60.02 & 47.31 & 97.20 & 48.56 & 53.09 & \underline{24.18} & \underline{97.18} \\
& EndoSRR~\cite{li2024endosrr} & 22.6 & 92.5M & 67.10 & 79.53 & \textbf{88.65} & 72.69 & 99.21 & 79.71 & 5.93 & 13.59 & 66.11 \\
& HFANet~\cite{hfanet} & 15.0 & 0.206M & 55.13 & 69.82 & 56.03 & \textbf{96.67} & 98.21 & 72.20 & 15.44 & 14.73 & 79.56 \\
& \cellcolor{lightgreenrow}\textbf{\ModelName{} (Ours)}
& \cellcolor{lightgreenrow}58.43
& \cellcolor{lightgreenrow}30.34M
& \cellcolor{lightgreenrow}\underline{69.91}
& \cellcolor{lightgreenrow}\underline{81.92}
& \cellcolor{lightgreenrow}84.41
& \cellcolor{lightgreenrow}82.30
& \cellcolor{lightgreenrow}\underline{99.29}
& \cellcolor{lightgreenrow}\underline{82.99}
& \cellcolor{lightgreenrow}\textbf{3.12}
& \cellcolor{lightgreenrow}\textbf{34.17}
& \cellcolor{lightgreenrow}\textbf{97.78} \\

\midrule
\multirow{7}{*}{\rotatebox{90}{\textbf{ENDORR}}}
& M2-Net~\cite{specularremoval} & 185.4 & 15.2M & 13.53 & 22.20 & 14.87 & \REPLACE{65.72}{\underline{65.72}} & 75.59 & 21.94 & 62.82 & 16.01 & 47.13 \\
& TSHRNet~\cite{tshrnet} & 74.5 & 118.8M & 13.04 & 22.13 & 14.76 & 60.42 & 80.26 & 21.95 & 62.52 & 16.61 & 57.54 \\
& SpecRemoval~\cite{specremoval} & 203.3 & 53.4M & \REPLACE{52.86}{\underline{52.86}} & \REPLACE{68.68}{\underline{68.68}} & \textbf{82.44} & 61.08 & \textbf{97.74} & \REPLACE{69.13}{\underline{69.13}} & \REPLACE{11.53}{\underline{11.53}} & 17.57 & 65.08 \\
& ICASP~\cite{icassp} & 12.8 & 4.2M & 11.38 & 19.29 & 12.62 & 57.76 & 76.46 & 18.03 & 64.42 & 17.34 & 67.17 \\
& EndoSRR~\cite{li2024endosrr} & 22.6 & 92.5M & 34.17 & 50.17 & 67.70 & 43.80 & 96.59 & 51.28 & 28.42 & 14.62 & 39.29 \\
& HFANet~\cite{hfanet} & 15.0 & 0.206M & 32.56 & 48.68 & 45.84 & 56.94 & 95.43 & 47.74 & 21.53 & \REPLACE{19.67}{\underline{19.67}} & \REPLACE{86.63}{\underline{86.63}} \\
& \cellcolor{lightgreenrow}\textbf{\ModelName{} (Ours)}
& \cellcolor{lightgreenrow}58.43
& \cellcolor{lightgreenrow}30.34M
& \cellcolor{lightgreenrow}\textbf{55.52}
& \cellcolor{lightgreenrow}\textbf{71.17}
& \cellcolor{lightgreenrow}\REPLACE{78.85}{\underline{78.85}}
& \cellcolor{lightgreenrow}\textbf{66.78}
& \cellcolor{lightgreenrow}\REPLACE{97.73}{\underline{97.73}}
& \cellcolor{lightgreenrow}\textbf{70.72}
& \cellcolor{lightgreenrow}\textbf{4.62}
& \cellcolor{lightgreenrow}\textbf{29.85}
& \cellcolor{lightgreenrow}\textbf{91.40} \\

\bottomrule
\end{tabular}}
\vspace{-2mm}
\end{table*}
\begin{figure*}[!htbp]
    \centering
    \includegraphics[width=0.9\textwidth]{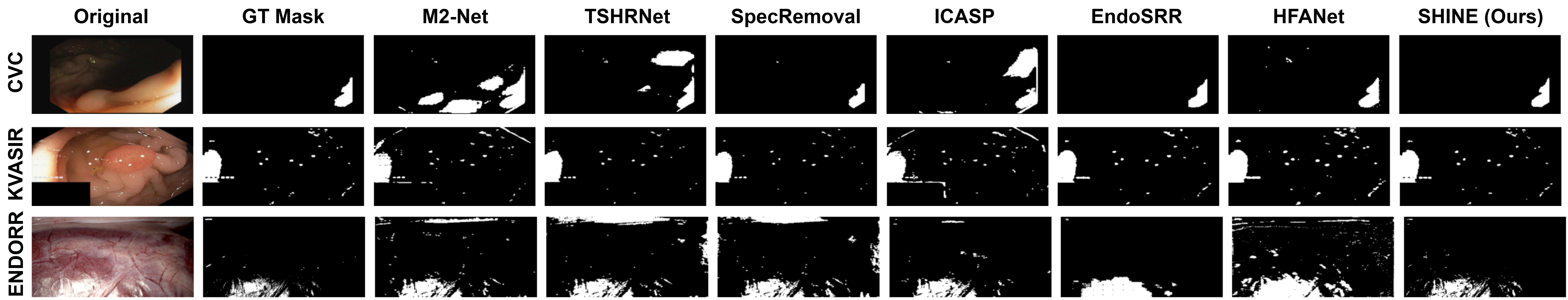}
    
    \vspace{-2mm}
    
    \caption{Qualitative comparison of highlight detection. Our method produces masks most closely aligned with the ground truth, accurately delineating both compact specular points and diffuse boundaries, while baselines exhibit under- or over-segmentation.}
    \label{fig:detection_samples2}
    \vspace{-5mm}
\end{figure*}

\begin{table}[!htbp]
    \small
    \centering
    \caption{Quantitative uncertainty evaluation of SHINE across datasets, reporting mean uncertainty and its correlation with segmentation error, with standard deviations.}
    \label{tab:uncertainity}
    \label{tab:uncertainty_analysis}

    \resizebox{0.35\textwidth}{!}{
    \begin{tabular}{ccc}
    \toprule
    \textbf{Dataset} 
    & \makecell{\textbf{Mean} \\ \textbf{Uncertainty}} 
    & \makecell{\textbf{Error--Uncertainty} \\ \textbf{Correlation}} \\
    \midrule
    \textbf{CVC} & $0.0084 \pm 0.0030$ & $0.3294 \pm 0.1273$ \\
    \textbf{KVASIR} & $0.0094 \pm 0.0023$ & $0.2873 \pm 0.0438$ \\
    \textbf{ENDORR} & $0.1977 \pm 0.0055$ & $0.4542 \pm 0.0737$ \\
    \bottomrule
    \end{tabular}
    }

    \vspace{-3mm}
\end{table}

\begin{figure}[!htbp]
    \centering
    \includegraphics[width=\linewidth]{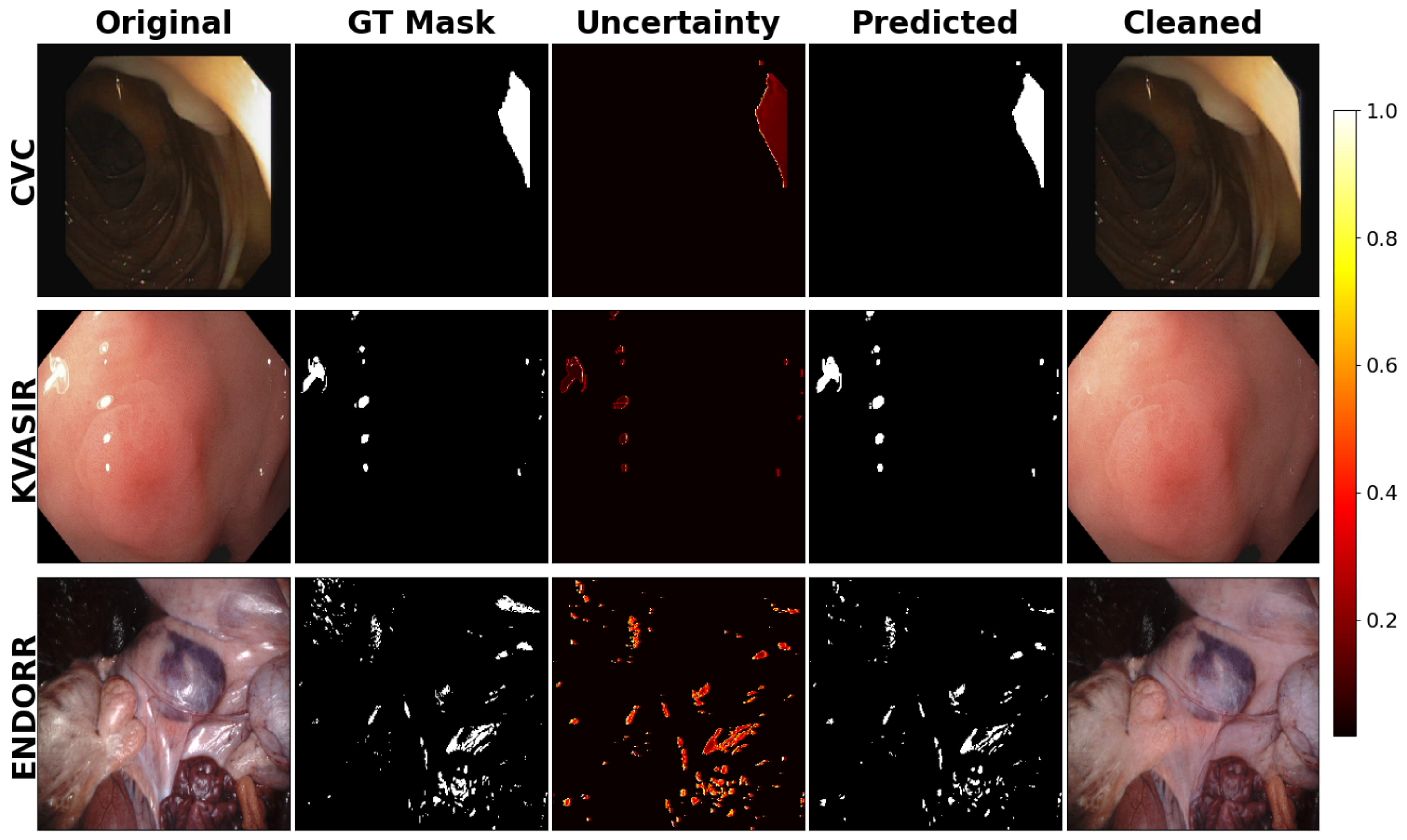}

    \vspace{-2mm}
    
    \caption{Uncertainty quantification results for SHINE (Ours) across datasets.}
    \label{fig:uncertainty_samples}
    \vspace{-5mm}
\end{figure}


\begin{figure*}[t]
    \vspace{-3mm}
    \centering
    \includegraphics[width=0.9\textwidth]{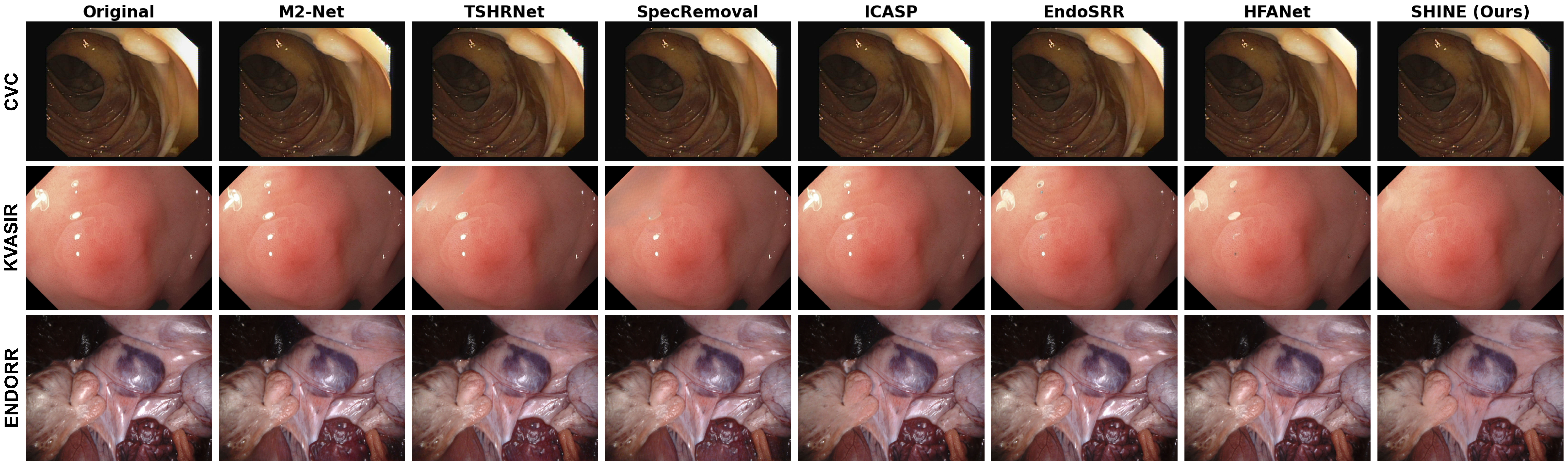}

    \vspace{-2mm}
    
    \caption{Qualitative comparison of highlight removal overlaid with ground truth annotations. Our method achieves seamless restoration with consistent texture and color fidelity, whereas baselines introduce color shifts, blurred textures, or residual reflections.}
    \label{fig:removed_samples}
    \vspace{-2mm}
\end{figure*}

\begin{table*}[!htbp]
\tiny
\centering
\caption{
Ablation study on \textbf{Kvasir-SEG}. DualPath: Cascaded Dual-Pathway;
MGSSA: Multi-Granularity State-Space Attention;
DESSR: Dynamic Evidential State-Space Reasoning;
BAER: Boundary-Aware Evidential Refinement; MED: Multi-scale Evidential Dirichlet;
\REPLACE{UCR: Uncertainty-Conditioned Removal.}{Gate: metrics computed on
$\hat{M}_{\mathrm{conf}}$ (Eq.~\eqref{eq:conf_mask}) rather than $\sigma(y_2)$.}
All metrics are in \% except HD95 ($\downarrow$); bold indicates the best.
}
\label{tab:abl_main}

\vspace{-2mm}

\resizebox{\linewidth}{!}{
\begin{tabular}{lccccc|ccccccc}
\toprule

\multirow{2}{*}{\textbf{Variant}}
& \multirow{2}{*}{\textbf{DualPath}}
& \multirow{2}{*}{\textbf{MGSSA}}
& \multirow{2}{*}{\textbf{DESSR}}
& \multirow{2}{*}{\textbf{BAER}}
& \multirow{2}{*}{\ADD{\textbf{Gate}}}
& \multicolumn{7}{c}{\textbf{Kvasir-SEG}} \\

\cmidrule(lr){7-13}

& & & & &
& \textbf{IoU}$\uparrow$
& \textbf{Dice}$\uparrow$
& \textbf{Prec.}$\uparrow$
& \textbf{Rec.}$\uparrow$
& \textbf{Acc.}$\uparrow$
& \textbf{MCC}$\uparrow$
& \textbf{HD95}$\downarrow$ \\

\midrule

V1
& \xmark & \xmark & \xmark & \xmark & \xmark
& 54.87 & 67.52 & 68.14 & 68.73 & 98.36 & 67.39 & 20.14 \\

V2
& \cmark & \xmark & \xmark & \xmark & \xmark
& 59.51 & 72.03 & 72.41 & 73.35 & 98.63 & 71.86 & 13.71 \\

V3
& \cmark & \cmark & \xmark & \xmark & \xmark
& 64.48 & 76.71 & 76.98 & 77.82 & 98.94 & 76.44 & 9.08 \\

V4
& \cmark & \cmark & \cmark & \xmark & \xmark
& 67.19 & 79.64 & 79.91 & 81.13 & 99.08 & 79.42 & 5.38 \\

V5
& \cmark & \xmark\,\ADD{(Swin-Attention)} & \cmark & \xmark & \cmark
& 65.36 & 77.82 & 78.14 & 79.21 & 98.99 & 77.57 & 6.67 \\

V6
& \cmark & \cmark & \xmark\,\ADD{(MED)} & \xmark & \cmark
& 66.24 & 78.77 & 79.18 & 80.31 & 99.04 & 78.57 & 4.91 \\

V7
& \cmark & \cmark & \cmark & \xmark & \cmark
& 68.97 & 80.98 & 78.55 & \textbf{83.76} & 99.18 & 80.65 & \textbf{3.01} \\

\midrule

\rowcolor{lightgreenrow}
\textbf{\ModelName{} (Ours)}
& \cmark & \cmark & \cmark & \cmark & \cmark
& \textbf{69.91}
& \textbf{81.92}
& \textbf{84.41}
& 82.30
& \textbf{99.29}
& \textbf{82.99}
& 3.12 \\

\bottomrule
\end{tabular}
}
\vspace{-3mm}
\end{table*}

\noindent\textbf{Dataset.}
We evaluate our method on 3 public endoscopic benchmarks commonly used for specular highlight detection and removal. The \textbf{CVC-ClinicDB} dataset contains 612 colonoscopy frames extracted from 29 video sequences~\cite{bernal2015wm}, and the \textbf{Kvasir-SEG} dataset comprises 1,000 gastrointestinal endoscopy images across varying resolutions~\cite{jha2019kvasir}. Since the original annotations target polyps rather than highlights, we obtain the highlight masks for CVC-ClinicDB and Kvasir-SEG using the HFANet mask generation pipeline~\cite{hfanet}. The \textbf{ENDORR} dataset\ADD{, released with EndoSRR}, is specifically designed for specular reflection removal, providing paired \ADD{highlight-free reference images}\REMOVE{endoscopic images} and corresponding highlight masks to evaluate both detection and inpainting stages~\cite{li2024endosrr}.

\noindent\textbf{Implementation Details.} 
All experiments were implemented in PyTorch and trained on a single NVIDIA L40S. Input images were resized to $256 \times 256$ and optimized using AdamW~\cite{loshchilov2019adamw} with an initial learning rate of $1\times10^{-3}$, a weight decay of $1\times10^{-5}$, and a cosine annealing scheduler. Models were trained for 150 epochs with a batch size of 2. Our network was trained with the objective of Eq.~\eqref{eq:total_loss} and gradient clipping. All baseline methods were trained and evaluated on identical \ADD{70/15/15 train/validation/test} splits to ensure a fair comparison.

\noindent\textbf{Quantitative Evaluation.} Table~\ref{tab:quanti} shows that SHINE achieves the best overall detection and removal performance on \REPLACE{CVC, KVASIR, and ENDORR}{CVC and ENDORR, and is competitive on KVASIR}. It attains the highest IoU/Dice/MCC on \REPLACE{all datasets}{CVC and ENDORR} \REPLACE{(CVC: 69.48/77.23/77.56; KVASIR: 74.88/85.23/84.94; ENDORR: 53.33/69.44/69.13)}{(CVC: 76.65/85.30/85.58; ENDORR: 55.52/71.17/70.72)}\ADD{, and ranks second on KVASIR (69.91/81.92/82.99) behind SpecRemoval (74.40/84.89/84.60)}. \ADD{Across all three datasets it obtains} the lowest HD95 \REPLACE{(14.01, 1.76, 5.37)}{(14.74, 3.12, 4.62)}\ADD{, including on KVASIR, where SpecRemoval reaches 4.02, indicating more precise boundary placement despite the lower overlap on that dataset}, with well-balanced precision--recall. For removal, SHINE yields the \REPLACE{best}{highest} PSNR/SSIM \REPLACE{(CVC: 42.17 dB/99.83\%; KVASIR: 35.42 dB/99.71\%; ENDORR: 26.20 dB/95.45\%)}{(CVC: 40.17 dB/99.31\%; KVASIR: 34.17 dB/97.78\%; ENDORR: 29.85 dB/91.40\%)} \ADD{among the compared methods}\REMOVE{, indicating superior reconstruction quality}. Table~\ref{tab:uncertainity} summarizes the evidential uncertainty across datasets, with error--uncertainty correlation reaching $0.4542$ on ENDORR. This uncertainty directly guides feature refinement and mask generation, while detailed comparisons are provided in the supplementary material.

\noindent\textbf{Qualitative Evaluation.} 
In Figures~\ref{fig:detection_samples2}, \ref{fig:uncertainty_samples} and \ref{fig:removed_samples}, SHINE delineates specular regions with sharp boundaries, produces spatially coherent uncertainty maps that concentrate at highlight borders, and restores visually consistent textures while suppressing reflection artifacts.

\noindent\textbf{Model Complexity.}
SHINE requires \REPLACE{55.97}{58.43} GFLOPs and \REPLACE{29.99M}{30.34M} parameters\ADD{ for the detection network}. Both lie inside the range of the compared methods in Table~\ref{tab:quanti} (12.8 to 203.3 GFLOPs, 0.206M to 118.8M parameters), so SHINE offers a balanced trade-off between efficiency and capacity.

\noindent\textbf{Ablation Study.}
Table~\ref{tab:abl_main} adds the components one at a time on \textbf{Kvasir-SEG}. The baseline V1, without any of the components, reaches 54.87 IoU, 67.52 Dice and 20.14 HD95. Introducing the cascaded dual-pathway (V2) raises IoU by +4.64 and reduces HD95 by 32\% to 13.71, through coarse-to-fine modulation that suppresses irrelevant background activations prior to refinement. Adding MGSSA (V3) yields the largest single-component gain (+4.97 IoU, HD95 down to 9.08), demonstrating that multi-granularity state-space attention captures both compact and diffuse highlight structures more effectively than convolution alone. Incorporating DESSR (V4) further improves IoU to 67.19 and lowers HD95 to 5.38, confirming that spatially coherent evidential gating mitigates overconfident boundary predictions. Substituting MGSSA with Swin-Attention (V5, 65.36 IoU) or DESSR with \ADD{MED (V6, 66.24 IoU) both underperform the corresponding full configuration without BAER (V7, 68.97 IoU),} \REPLACE{validating that the gains come from the proposed modules specifically and not from generic attention or dropout-based uncertainty}{indicating that the gains are not reproduced by generic attention or alternative evidential uncertainty under matched placement}. The full SHINE model, adding BAER on top of V7, achieves the best IoU (69.91), Dice (81.92), precision (84.41), accuracy (99.29), and MCC (82.99), at a marginal HD95 cost (3.12 vs.\ V7's 3.01)\ADD{. Since BAER corrects only where the Sobel saliency of Eq.~\eqref{eq:boundary_fbaer} is large, it reshapes the contour rather than removing distant components, so this tail statistic moves slightly while precision, IoU, and MCC all improve}\REMOVE{, evidencing complementary synergy between state-space reasoning, evidential uncertainty, and boundary-aware refinement}.


\section{Conclusion}

We introduced SHINE, a unified framework for specular highlight detection and removal in medical imaging that incorporates uncertainty estimation into both detection and restoration, addressing the limitations of deterministic segmentation. It combines a cascaded dual-pathway architecture with Multi-Granularity State Space Attention for long-range spatial modeling, \REPLACE{State Space Evidential Uncertainty Refinement}{DESSR-BAER} for boundary-aware uncertainty estimation, and an uncertainty-conditioned multi-pass restoration pipeline for adaptive tissue reconstruction. Experimental evaluation on 3 public endoscopic benchmarks demonstrates improvements in highlight detection, \REPLACE{uncertainty calibration}{uncertainty-aware boundary refinement}, and image reconstruction quality, indicating the potential of integrating state space modeling with evidential learning for uncertainty-guided medical image enhancement. Future work will study self-distillation~\cite{das2026fspo,das2026muonrt} to compress the cascade, and denoising under severe domain shift~\cite{Shukla_2026} for robustness across endoscopic devices.

{
    \small
    \bibliographystyle{ieeenat_fullname}
    \bibliography{main}
}

\appendix
\maketitlesupplementary

\setlength{\tabcolsep}{4pt}
\renewcommand{\arraystretch}{1.05}
\captionsetup[table]{skip=4pt}
\captionsetup[figure]{skip=6pt}

\setcounter{section}{0}

\section{Overview}
This supplementary material provides comprehensive architectural specifications, runtime latency and throughput profiling, out-of-distribution resolution transfer benchmarks, hyperparameter sensitivity analysis, probabilistic uncertainty evaluations, and per-stage computational breakdowns for the proposed \ModelName{} framework.

\begin{table*}[t!]
\centering
\begin{minipage}[t]{0.48\textwidth}
\scriptsize
\centering
\caption{Inference latency, throughput, peak GPU memory, parameter count, and GFLOPs of the Mamba-based \ModelName{} and parameter-matched Swin-Attention baselines across input resolutions. Measurements use batch size~2 on an NVIDIA L40S GPU.}
\label{tab:s1_latency}
\resizebox{\linewidth}{!}{%
\begin{tabular}{llccccc}
\toprule
\textbf{Variant} & \textbf{Res.} & \textbf{Latency (ms)} & \textbf{FPS} & \textbf{Peak mem (MB)} & \textbf{Params (M)} & \textbf{GFLOPs} \\
\midrule
\rowcolor{lightgreenrow} & 128 & 50.09 $\pm$ 0.81 & 20.0 & 196 & & 14.6 \\
\rowcolor{lightgreenrow} & 256 & 50.63 $\pm$ 0.44 & 19.8 & 329 & & 58.4 \\
\rowcolor{lightgreenrow} & 384 & 59.81 $\pm$ 0.48 & 16.7 & 549 & & 131.5 \\
\rowcolor{lightgreenrow} & 512 & 88.56 $\pm$ 0.04 & 11.3 & 857 & & 233.7 \\
\rowcolor{lightgreenrow} \multirow{-5}{*}{\textbf{Mamba}} & 640 & 147.35 $\pm$ 0.05 & 6.8 & 1256 & \multirow{-5}{*}{30.34} & 365.2 \\
\midrule
& 128 & 55.20 $\pm$ 0.55 & 18.1 & 201 & & 15.0 \\
& 256 & 56.37 $\pm$ 0.50 & 17.7 & 345 & & 60.0 \\
& 384 & 66.73 $\pm$ 0.43 & 15.0 & 585 & & 135.1 \\
& 512 & 102.85 $\pm$ 0.26 & 9.7 & 920 & & 240.1 \\
\multirow{-5}{*}{\textbf{Swin-Attention}} & 640 & 165.85 $\pm$ 0.18 & 6.0 & 1353 & \multirow{-5}{*}{30.44} & 375.2 \\
\bottomrule
\end{tabular}%
}
\end{minipage}%
\hfill
\begin{minipage}[t]{0.49\textwidth}
\scriptsize
\centering
\caption{Resolution transfer evaluation on ENDORR. Models trained at $256\times256$ ($\dagger$) are evaluated at different test resolutions without fine-tuning. ``Gap'' denotes the absolute IoU difference between the two methods, with the sign indicating whether Swin-Attention ($-$) or \ModelName{} ($+$) performs better.}
\label{tab:s3_final}
\resizebox{\linewidth}{!}{%
\begin{tabular}{llccccccc}
\toprule
\textbf{Res.} & \textbf{Model} & \textbf{IoU} & \textbf{Dice} & \textbf{Prec.} & \textbf{Rec.} & \textbf{HD95$\downarrow$} & \textbf{Lat.\ (ms)} & \textbf{Gap (pp)} \\
\midrule
\rowcolor{lightgreenrow} & \quad SHINE & 49.55 & 66.06 & 62.80 & \textbf{71.43} & \textbf{3.69} & 50.1 & -- \\
\multirow{-2}{*}{128} & \quad Swin-Attention & \textbf{59.17} & \textbf{74.00} & \textbf{81.45} & 69.03 & 3.94 & 55.2 & $-9.62$ \\
\midrule
\rowcolor{lightgreenrow} & \quad SHINE$^{\dagger}$ & 55.52 & 71.17 & 78.85 & \textbf{66.78} & 4.62 & 50.6 & -- \\
\multirow{-2}{*}{256$^{\dagger}$} & \quad Swin-Attention$^{\dagger}$ & \textbf{58.26} & \textbf{73.11} & \textbf{88.22} & 64.13 & \textbf{3.45} & 56.4 & $-2.74$ \\
\midrule
\rowcolor{lightgreenrow} & \quad SHINE & \textbf{56.44} & \textbf{72.00} & 77.63 & \textbf{69.87} & 6.66 & 88.6 & -- \\
\multirow{-2}{*}{512} & \quad Swin-Attention & 54.10 & 69.32 & \textbf{90.23} & 58.76 & \textbf{4.63} & 102.9 & $+2.34$ \\
\midrule
\rowcolor{lightgreenrow} & \quad SHINE & \textbf{54.04} & \textbf{69.61} & 83.21 & \textbf{63.37} & 14.64 & 432.1 & -- \\
\multirow{-2}{*}{1024} & \quad Swin-Attention & 46.05 & 61.38 & \textbf{93.48} & 48.56 & \textbf{13.08} & 447.2 & $+7.99$ \\
\bottomrule
\end{tabular}%
}
\end{minipage}
\end{table*}

\section{Efficiency Profiling \& Computational Complexity}
We conduct detailed computational complexity and inference speed measurements across five canonical input resolutions ($128\times128$, $256\times256$, $384\times384$, $512\times512$, and $640\times640$) on a single NVIDIA L40S GPU with batch size~2. Table~\ref{tab:s1_latency} reports latency, throughput, peak GPU memory, parameter count, and GFLOPs for the Mamba-based \ModelName{} and the parameter-matched Swin-Attention baseline. \ModelName{} consistently provides lower latency, higher throughput, and lower peak memory at comparable parameter counts. We also evaluated a conventional multi-head self-attention (MHSA) replacement for the MGSSA blocks; however, its memory demand was prohibitive when instantiated at all eight MGSSA locations, preventing reliable full-resolution profiling. We therefore use Swin-Attention as the reproducible attention baseline.

\section{Out-of-Distribution Resolution Generalization}
To evaluate model robustness under severe scale shifts, models trained at $256\times256$ pixels ($\dagger$) are evaluated directly on testing resolutions ranging from $128\times128$ to $1024\times1024$ without fine-tuning. Table~\ref{tab:s3_final} details the cross-resolution segmentation metrics (IoU, Dice, Precision, Recall, HD95) and inference latency on the ENDORR dataset. \ModelName{} exhibits superior generalization capability at higher testing resolutions: at $512\times512$, \ModelName{} achieves an IoU of $56.44\%$ ($72.00\%$ Dice) compared to $54.10\%$ IoU ($69.32\%$ Dice) for Swin-Attention ($+2.34$ pp gap), and at $1024\times1024$, \ModelName{} maintains a strong IoU of $54.04\%$ ($69.61\%$ Dice) whereas Swin-Attention degrades to $46.05\%$ IoU ($61.38\%$ Dice, $+7.99$ pp gap).

\section{Hyperparameter Sensitivity \& Component Analysis}

We report comprehensive one-at-a-time hyperparameter sensitivity experiments on Kvasir-SEG in Table~\ref{tab:e7_sensitivity}. We evaluate the sensitivity of $\lambda_{\mathrm{kl}}$, dilation width, and mask threshold, and separately examine the number of MAMP passes. All sensitivity metrics are reported on the ungated $\sigma(y_2)$ mask, whereas under the gated mask used in the main text the default configuration scores 69.91 IoU and 81.92 Dice. The reported training configuration uses 150 epochs, batch size 2, AdamW with an initial learning rate of $1\times10^{-3}$ and weight decay of $1\times10^{-5}$. The reported MAMP configuration uses one pass.
\begin{enumerate}[leftmargin=*,itemsep=1pt,topsep=2pt,parsep=0pt]
    \item \textbf{KL Regularization Weight ($\lambda_{\mathrm{kl}}$):} Evaluated across the values shown in Table~\ref{tab:e7_sensitivity}. The best performance is obtained at $\lambda_{\mathrm{kl}}=1\times10^{-8}$, with 70.59\% IoU and 82.06\% Dice.
    \item \textbf{Dilation Width ($k$):} Evaluated across $k \in \{0, 3, 5, 7, 9, 11\}$. Smaller dilation kernels preserve tighter highlight boundaries, with $k=0$ achieving the best performance.
    \item \textbf{Mask Threshold:} Evaluated across thresholds from 0.3 to 0.7. The default threshold of 0.5 gives the best performance, with 70.59\% IoU and 82.06\% Dice.
    \item \textbf{MAMP Passes:} Evaluated for $n \in \{1,2,3\}$. Restoration quality varies little across passes, with PSNR$_{\mathrm{mask}}$ highest at two passes and SSIM$_{\mathrm{mask}}$ highest at one pass.
\end{enumerate}

\begin{table}[t]
\centering
\scriptsize
\setlength{\tabcolsep}{6pt}
\caption{One-at-a-time sensitivity analysis of the KL regularization weight ($\lambda_{\mathrm{kl}}$), dilation width ($k$), and mask threshold on Kvasir-SEG. Shaded rows indicate the settings used in the reported model.}
\label{tab:e7_sensitivity}
\begin{tabular}{@{}llcc@{}}
\toprule
\textbf{Parameter} & \textbf{Value} & \textbf{IoU} & \textbf{Dice} \\
\midrule
\rowcolor{lightgreenrow} & $1\times10^{-8}$ & 70.59 & 82.06 \\
& $5\times10^{-9}$ & 70.56 & 82.04 \\
& $1\times10^{-9}$ & 70.51 & 82.01 \\
& 0 & 70.42 & 81.94 \\
& $5\times10^{-8}$ & 69.97 & 81.60 \\
& $1\times10^{-7}$ & 69.63 & 81.28 \\
& $5\times10^{-7}$ & 69.18 & 80.91 \\
\multirow{-8}{*}{\textbf{$\lambda_{\mathrm{kl}}$}} & $1\times10^{-6}$ & 68.74 & 80.47 \\
\midrule
\rowcolor{lightgreenrow} & 0 & 70.59 & 82.06 \\
& 3 & 59.22 & 73.67 \\
\multirow{-2}{*}{\textbf{Dilation $k$}} & 5 & 41.81 & 57.92 \\
& 7 & 32.84 & 48.30 \\
& 9 & 26.25 & 40.47 \\
& 11 & 21.69 & 34.62 \\
\midrule
& 0.3 & 68.83 & 80.44 \\
& 0.4 & 69.63 & 81.29 \\
\rowcolor{lightgreenrow} & 0.5 & 70.59 & 82.06 \\
\multirow{-4}{*}{\textbf{Mask thresh.}} & 0.6 & 68.77 & 80.61 \\
& 0.7 & 67.50 & 79.60 \\
\bottomrule
\end{tabular}
\vspace{-5mm}
\end{table}

\section{Uncertainty Estimation \& Quality Analysis}
We evaluate the quality of the pixel-wise predictive uncertainty generated by \ModelName{}. Table~\ref{tab:e1_calibration} reports the area under the ROC curve (AUROC), the area under the precision-recall curve (AUPR), the area under the risk-coverage curve (AURC), Spearman rank correlation ($\rho$), and expected calibration error (ECE) on the test splits of Kvasir-SEG, CVC-ClinicDB, and ENDORR. Table~\ref{tab:e1_brier_nll} provides additional Brier-score and negative log-likelihood (NLL) results. Across all datasets, vacuity does not provide a measurable advantage over simpler baselines. We therefore restrict our interpretation to empirical uncertainty quality comparisons and do not claim that the proposed uncertainty is calibrated.

\begin{table}[t]
\centering
\scriptsize
\setlength{\tabcolsep}{3pt}
\caption{Pixel-wise uncertainty quality evaluation on the test splits of Kvasir-SEG, CVC-ClinicDB, and ENDORR. Higher AUROC, AUPR, and Spearman correlation, and lower AURC and ECE, indicate better performance.}
\label{tab:e1_calibration}
\resizebox{\columnwidth}{!}{%
\begin{tabular}{@{}lccccc@{}}
\toprule
\textbf{Uncertainty source} & \textbf{AUROC$\uparrow$} & \textbf{AUPR$\uparrow$} & \textbf{AURC$\downarrow$} &
\textbf{Spearman $\rho$} & \textbf{ECE$\downarrow$} \\
\midrule
\multicolumn{6}{@{}l}{\textit{kvasir}} \\
\rowcolor{lightgreenrow} \quad vacuity KS   & 0.9824 & 0.3582 & 0.0002 & 0.132 $\pm$ 0.033 & 0.0065 \\
\quad softmax conf & 0.9903 & 0.3758 & 0.0001 & 0.142 $\pm$ 0.029 & 0.0062 \\
\quad pred entropy & 0.9897 & 0.3742 & 0.0001 & 0.140 $\pm$ 0.029 & 0.0060 \\
\quad edl plain    & 0.9856 & 0.3614 & 0.0002 & 0.135 $\pm$ 0.033 & 0.0063 \\
\addlinespace[2pt]
\multicolumn{6}{@{}l}{\textit{cvc}} \\
\rowcolor{lightgreenrow} \quad vacuity KS   & 0.9885 & 0.2212 & 0.0000 & 0.073 $\pm$ 0.023 & 0.0018 \\
\quad softmax conf & 0.9965 & 0.3535 & 0.0000 & 0.077 $\pm$ 0.025 & 0.0018 \\
\quad pred entropy & 0.9965 & 0.3535 & 0.0000 & 0.080 $\pm$ 0.024 & 0.0018 \\
\quad edl plain    & 0.9885 & 0.2212 & 0.0000 & 0.073 $\pm$ 0.023 & 0.0018 \\
\addlinespace[2pt]
\multicolumn{6}{@{}l}{\textit{endorr}} \\
\rowcolor{lightgreenrow} \quad vacuity KS   & 0.9373 & 0.3039 & 0.0022 & 0.230 $\pm$ 0.031 & 0.0174 \\
\quad softmax conf & 0.9525 & 0.3477 & 0.0017 & 0.239 $\pm$ 0.039 & 0.0174 \\
\quad pred entropy & 0.9525 & 0.3477 & 0.0017 & 0.239 $\pm$ 0.039 & 0.0174 \\
\quad edl plain    & 0.9373 & 0.3039 & 0.0022 & 0.230 $\pm$ 0.031 & 0.0174 \\
\bottomrule
\end{tabular}}
\end{table}

\begin{table}[t]
\centering
\scriptsize
\setlength{\tabcolsep}{3pt}
\caption{Pixel-wise probabilistic evaluation on the test splits using Brier score and negative log-likelihood (NLL) for probability-producing methods. Lower values indicate better probabilistic quality. Predictive entropy is included as a confidence derived baseline.}
\label{tab:e1_brier_nll}
\resizebox{\columnwidth}{!}{%
\begin{tabular}{@{}lcccccc@{}}
\toprule
\multirow{2}{*}{\textbf{Method}}
& \multicolumn{2}{c}{\textbf{Kvasir}}
& \multicolumn{2}{c}{\textbf{CVC}}
& \multicolumn{2}{c}{\textbf{ENDORR}} \\
\cmidrule(lr){2-3} \cmidrule(lr){4-5} \cmidrule(lr){6-7}
& \textbf{Brier$\downarrow$} & \textbf{NLL$\downarrow$}
& \textbf{Brier$\downarrow$} & \textbf{NLL$\downarrow$}
& \textbf{Brier$\downarrow$} & \textbf{NLL$\downarrow$} \\
\midrule
\rowcolor{lightgreenrow} \ModelName{} DESSR uncertainty
& 0.006021 & 0.028901
& 0.001866 & \textbf{0.009587}
& 0.019959 & 0.089720 \\
Softmax confidence
& 0.006018 & 0.028912
& 0.001866 & \textbf{0.009587}
& 0.019959 & 0.089720 \\
Predictive entropy
& 0.006025 & 0.028893
& 0.001866 & \textbf{0.009587}
& 0.019959 & 0.089720 \\
Plain EDL (Dirichlet mean)
& \textbf{0.005745} & \textbf{0.027765}
& \textbf{0.001775} & 0.010316
& \textbf{0.019877} & \textbf{0.086710} \\
\bottomrule
\end{tabular}}
\end{table}

\section{Per-Stage Pipeline Cost Breakdown}
Table~\ref{tab:s2_breakdown} summarizes the per-stage latency and GFLOPs breakdown at $256\times256$ input resolution for the detector, the MAMP restoration module (incorporating LaMa), and the integrated end-to-end pipeline.

\begin{table}[t]
\centering
\scriptsize
\setlength{\tabcolsep}{6pt}
\caption{Per-stage computational cost at $256\times256$ resolution with batch size~2. Latency and throughput are reported separately for the detector, one MAMP pass including LaMa, and the complete end-to-end pipeline.}
\label{tab:s2_breakdown}
\begin{tabular}{@{}lccc@{}}
\toprule
\textbf{Stage} & \textbf{Latency (ms)} & \textbf{FPS} & \textbf{GFLOPs} \\
\midrule
Detector only               & 50.20 $\pm$ 0.75 & 19.92 & 58.43 \\
MAMP $\times$1 (incl.\ LaMa) & 41.77 $\pm$ 0.51 & 23.94 & \texttt{n/a} \\
\rowcolor{lightgreenrow} Full pipeline ($n{=}1$)     & 93.89 $\pm$ 0.36 & 10.65 & \texttt{n/a} \\
\bottomrule
\end{tabular}
\end{table}

\end{document}